\pdfoutput=1
\documentclass[11pt]{article}
\usepackage[final]{acl}   %
\usepackage{times}
\usepackage{latexsym}
\usepackage[T1]{fontenc}
\usepackage[utf8]{inputenc}
\usepackage{microtype}
\usepackage{inconsolata}
\usepackage{graphicx}
\usepackage{booktabs}
\usepackage{amsmath}
\usepackage{adjustbox}

\graphicspath{{figures/}}
\newcommand{\indim}{InDIM-small}
\hypersetup{pdftitle={InDIM: Compact Encoders for Indian Languages}, pdfauthor={Sudalai Rajkumar, Sairaam Varadarajan}}

\title{InDIM: Compact Encoders for Indian Languages}

\author{Sudalai Rajkumar \\
  CobuildX AI \\
  \texttt{srk@cobuildx.ai} \And
  Sairaam Varadarajan \\
  CobuildX AI \\
  \texttt{sai@cobuildx.ai}}

\begin{document}
\maketitle

\begin{abstract}
Indian-language text arrives in native scripts, in Latin-script romanization and mixed with English, yet most Indic
encoders are trained mainly on native-script text and spend most of their parameters on large vocabularies. We
present \indim{}, a 32M-parameter encoder for 12 Indian languages and English. It pairs a 128K-piece Unigram
tokenizer, built for native, romanized and code-mixed text, with a factorized 128-dimensional embedding that keeps
the large vocabulary cheap. We initialise it from mmBERT-small and continue training on Indian-language text. Along
the way we find that an activation outlier inherited from the initial model grows during continued training until
it overflows fp16 and damages int8 inference; weight decay, a residual cap and a penalty on MLP inputs during the
learning-rate decay remove the problem at no cost in loss. Fine-tuned on 15 benchmarks under one protocol,
\indim{} is never clearly worse than its 140M-parameter parent, is clearly better on intent, slot filling and one
PII benchmark, and runs 2.7$\times$ faster on CPU. It is clearly ahead of the same-size IndicBERT v1 on seven of the
12 benchmarks with three seeds and level on the other five. It is competitive with 278--307M-parameter encoders on PII
detection, hate detection and named entities, slightly behind IndicBERT v2 on intent and slot filling, and clearly behind on
sentiment. Unlike the 278M IndicBERT v2, it stays accurate under int8 quantisation. We release the model, its tokenizer, ONNX
exports and four fine-tuned task models under Apache-2.0.
\end{abstract}

\section{Introduction}\label{sec:intro}

Text in Indian languages is written in several ways at once. The same sentence may appear in its native script, in
the Latin script with informal and inconsistent spellings, or mixed with English inside one sentence
\citep{roark2020dakshina}. Messages, reviews, search queries and customer-support chats are often romanized or
code-mixed, while most curated corpora, and the encoders trained on them, are dominated by native-script text
\citep{kakwani2020indicnlpsuite,doddapaneni2023indicbertv2}; MuRIL \citep{khanuja2021muril} is a notable exception
that adds transliterated text to its training data.

Existing Indic encoders are also large for many practical uses, and most of their size is vocabulary. IndicBERT v2
\citep{doddapaneni2023indicbertv2} has 278M parameters with a 250K-piece vocabulary at width 768, so its input
embedding alone holds about 192M parameters; MuRIL \citep{khanuja2021muril} has 236M parameters with 197K pieces
(about 151M in the embedding). Classification and tagging services that must run on CPUs, at low cost or on
devices need models that are an order of magnitude smaller, yet a small model cannot afford a large vocabulary, and a
small vocabulary splits Indian-language words, especially romanized ones, into many pieces
\citep{rust2021tokenizer,petrov2023tokenizer}.

We present \indim{} (Indic Decision Intelligence Models), a 32M-parameter encoder for 12 Indian languages and English
that reads native-script, romanized and code-mixed text. Three choices make it small without giving up the
vocabulary. First, a 128K-piece Unigram tokenizer \citep{kudo2018subword} trained for all three kinds of text: it
needs the fewest tokens per word of seven tokenizers on romanized and code-mixed text, and about 9\% more than
IndicBERT v2 on native script with about half the vocabulary (\S\ref{sec:tokenizer}). Second, a factorized
128-dimensional embedding \citep{lan2020albert}, shared with the output layer, which keeps the 128K vocabulary to
about 16M parameters (\S\ref{sec:model}). Third, initialisation from mmBERT-small \citep{marone2025mmbert}, a
ModernBERT-style multilingual encoder \citep{warner2024modernbert}: we transfer its weights to the new vocabulary and
continue training for 21B tokens on Indian-language text (\S\ref{sec:training}).

Continued training brought an unexpected problem. A single channel in one MLP layer, already large in mmBERT-small,
grew roughly 18-fold during our training until it overflowed fp16 and made int8 inference unusable. Such outlier
dimensions are known in BERT-style models and large language models
\citep{kovaleva2021bertbusters,bondarenko2021quant,dettmers2022llmint8,sun2024massive}; here the outlier came with the
initial weights and was amplified by further training. We show that weight decay and a cap on residual activations
fix fp16, and that a penalty on MLP inputs during the learning-rate decay brings int8 damage close to that of the
starting model, without hurting the masked-language-modelling loss (\S\ref{sec:outliers}).

We fine-tune \indim{}, mmBERT-small, mmBERT-base and IndicBERT v2 under one protocol, tuning only the learning
rate per model, on 15 benchmarks: intent
classification and slot filling, sentiment (including the public Hinglish SentiMix set), PII detection on our test set and three independent ones, abuse and hate
detection, named entities, and two tasks trained on English only (\S\ref{sec:results}). On the 12 benchmarks with three
seeds, \indim{} is clearly better than its 140M-parameter parent on three and level on the other nine, and it runs
2.7$\times$ faster on CPU. It is clearly ahead of IndicBERT v1, the only existing Indic encoder of its size, on
seven of the 12 benchmarks with three seeds (intent, sentiment, slot filling and three PII benchmarks) and level
on the other five. Against the 278M IndicBERT v2 it is ahead or level on all five PII benchmarks and level
on abuse and hate detection, about one point behind on intent and slot filling and two on named entities, and
clearly behind on sentiment and on cross-lingual retrieval in native script. Under int8 quantisation its hidden
states stay almost unchanged, while IndicBERT v2's do not.

Our contributions are:
\begin{itemize}
  \item a tokenizer for native, romanized and code-mixed Indian-language text, compared with six existing
    multilingual and Indic tokenizers (\S\ref{sec:tokenizer});
  \item \indim{}, a 32M-parameter encoder built by continued training from mmBERT-small with a factorized embedding
    (\S\ref{sec:model}, \S\ref{sec:training});
  \item an analysis of an activation outlier inherited from the initial model and a training recipe that keeps the
    model exact in fp16 and robust in int8 (\S\ref{sec:outliers});
  \item an evaluation of \indim{}, three larger encoders and one of the same size under one fine-tuning protocol on
    15 benchmarks, with
    CPU latency (\S\ref{sec:results});
  \item an open release of the model, tokenizer, ONNX exports and four fine-tuned task models under Apache-2.0
    \citep{indim2026}.
\end{itemize}

\section{Related Work}\label{sec:related}

\paragraph{Indic and multilingual encoders.}
IndicBERT \citep{kakwani2020indicnlpsuite} is an ALBERT-style model trained on IndicCorp, 8.8B tokens in 11 Indian
languages and Indian English. IndicBERT v2 \citep{doddapaneni2023indicbertv2} scales the corpus to 20.9B tokens in 24
languages, trains a 278M-parameter BERT-base model and introduces the IndicXTREME benchmark. MuRIL
\citep{khanuja2021muril} adds translated and transliterated text to its training data and is evaluated on
transliterated test sets. General multilingual encoders such as XLM-R \citep{conneau2020xlmr} and mmBERT
\citep{marone2025mmbert} cover Indian languages among many others; mmBERT, trained on 3T tokens with a
ModernBERT-style architecture \citep{warner2024modernbert}, is the starting point of \indim{}. Ettin
\citep{weller2025ettin} provides encoders down to 17M parameters, but for English. To our knowledge no encoder in
the 30M range targets Indian languages in native, romanized and code-mixed form together.

\paragraph{Tokenization.}
Unigram language-model segmentation \citep{kudo2018subword}, implemented in SentencePiece
\citep{kudo2018sentencepiece}, is a common choice for multilingual models. Tokenizers built for many languages give
some languages much longer token sequences than others \citep{petrov2023tokenizer}, and a tokenizer fitted to the
target language improves downstream results nearly as much as more pretraining data \citep{rust2021tokenizer}.
Factorizing the embedding into a small table and a projection \citep{lan2020albert} lets a small model keep a large
vocabulary.

\paragraph{Romanized and code-mixed text.}
The Dakshina dataset \citep{roark2020dakshina} provides native-script and romanized text for 12 South Asian languages
and shows how varied Latin-script spellings are. Transliteration models such as IndicXlit
\citep{madhani2022aksharantar} make it possible to produce romanized text at scale, and Sangraha
\citep{khan2024indicllmsuite} releases machine-romanized text for Indian languages.

\paragraph{Activation outliers and quantisation.}
Transformers develop a few hidden dimensions with very large values. In BERT-style models they are tied to token
frequency and disrupt the model when removed \citep{kovaleva2021bertbusters,puccetti2022outliers}; they are the main
obstacle to int8 inference \citep{bondarenko2021quant,dettmers2022llmint8}, and in large language models a handful of
``massive activations'' act as fixed biases \citep{sun2024massive}. Their growth during training depends on optimizer settings \citep{he2024outlierfeatures}, and weight decay
controls their scale \citep{mcclendon2026lifecycle}. Remedies change inference, such as mixed-precision decomposition
\citep{dettmers2022llmint8}, or change
training: clipped softmax and gated attention \citep{bondarenko2023quantizable}, a different optimizer and
normalization \citep{park2025osp}, or a kurtosis penalty on activations \citep{nrusimha2024actreg}. We study a
related case: an outlier present in the initial weights that continued pretraining amplifies, and a penalty applied
only in the final learning-rate decay.

\section{Tokenizer}\label{sec:tokenizer}

\paragraph{Requirements.}
We first surveyed seven existing tokenizers, six multilingual or Indic and one English-only reference, on the same
test sets: FLORES devtest sentences in native
script and transliterated into the Latin script \citep{goyal2022flores101,nllb2022}, human-typed romanized and
code-mixed text from Dakshina \citep{roark2020dakshina}, and English. Two findings shaped the design. The tokenizers
that are most efficient on native script, IndicBERT v1, IndicBERT v2 and MuRIL, are lossy: they lowercase,
normalize characters or change spacing, so no test set round-trips exactly (Table~\ref{tab:tokenizer}). And these tokenizers need more tokens for the same
sentences written in the Latin script: 1.4--1.55$\times$ for IndicBERT v2 and MuRIL, and 1.7--1.8$\times$ for IndicBERT v1.

\paragraph{Design.}
The tokenizer is a SentencePiece Unigram model \citep{kudo2018subword,kudo2018sentencepiece} with byte fallback,
NFC normalization applied before training and no normalization inside the model, whitespace kept as is and digits
split into single characters, so that every input round-trips exactly. The vocabulary is divided roughly equally
between the 12 Indian languages, with Devanagari and Bengali--Assamese, which serve two languages each, getting about
twice the share; about a third of the pieces are Latin script, of which about 45\% is English and the rest
romanized and code-mixed Indian-language text. The 128K master vocabulary is ordered so that its top 96K, 64K and 48K
pieces form usable smaller tokenizers with the same token IDs, for smaller models in the same family. The training
text, 716M characters, combines native-script text, English, and natural and synthetic romanized text.

\paragraph{Design search.}
Before fixing these choices we trained 81 tokenizers: 60 single-script tokenizers at 2K--64K pieces to find how many
pieces each script needs, 9 joint tokenizers at 32K--128K with low, medium and high Latin shares, and 12 runs comparing
separately trained and nested vocabularies and three design variants at 64K (BPE, no digit splitting, full character
coverage). Unigram needed fewer tokens than BPE on every kind of text (BPE needed 5.5\% more on natural romanized text at
64K), and the nested subsets came within 4\% of tokenizers trained separately at the same size, better on romanized
and code-mixed text and slightly worse on native script.

\begin{figure}[t]
\centering
\includegraphics[width=\columnwidth]{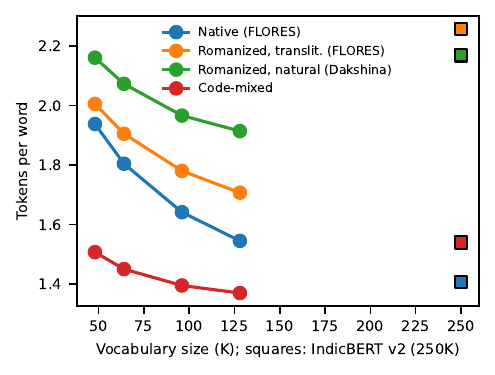}
\caption{Tokens per word for the nested 48K--128K subsets of our tokenizer by kind of text; squares mark IndicBERT v2
(250K pieces).}
\label{fig:vocab}
\end{figure}

\paragraph{Result.}
Table~\ref{tab:tokenizer} compares the 128K tokenizer with the six existing ones. It needs the fewest tokens per word
on transliterated romanized, natural romanized and code-mixed text, 1.71 against 2.26 for IndicBERT v2 on
transliterated text. On native script it needs about 9\% more tokens than IndicBERT v2 (1.54 against 1.41) with about
half of IndicBERT v2's 250K vocabulary, and on English about 14\% more than mmBERT. Figure~\ref{fig:vocab} shows how
the cost on each kind of text changes across the nested subsets.

\begin{table*}[t]
\centering
\small
{\setlength{\tabcolsep}{4pt}\adjustbox{max width=\linewidth}{\begin{tabular}{lrrrrrrr}
\toprule
Register & InDIM (ours) & IndicBERT v2 & MuRIL & IndicBERT v1 & XLM-R & mmBERT & Sarvam-1 \\
\midrule
Native (FLORES) & 1.54 & \textbf{1.41} & 1.47 & 1.66 & 2.04 & 3.83 & 2.53 \\
Romanized, translit. (FLORES) & \textbf{1.71} & 2.26 & 2.30 & 2.89 & 2.52 & 2.57 & 3.52 \\
Romanized, natural (Dakshina) & \textbf{1.91} & 2.17 & 2.22 & 2.81 & 2.44 & 2.51 & 3.46 \\
Code-mixed & \textbf{1.37} & 1.54 & 1.50 & 1.75 & 1.52 & 1.51 & 2.12 \\
English (FLORES) & 1.21 & 1.08 & 1.10 & 1.23 & 1.24 & \textbf{1.06} & 1.26 \\
\bottomrule
\end{tabular}
}}
\caption{Tokens per word, macro-averaged over the Indian languages (lower is better). Native and transliterated
romanized: FLORES devtest; natural romanized and code-mixed: Dakshina. Vocabulary sizes in thousands. Exact round
trip on every set holds for our tokenizer, mmBERT and Sarvam-1; IndicBERT v1, IndicBERT v2 and MuRIL round-trip
none of the sets exactly, XLM-R 71\% of sentences in its worst set.}
\label{tab:tokenizer}
\end{table*}

\section{Model}\label{sec:model}

\indim{} uses the ModernBERT architecture \citep{warner2024modernbert}: pre-normalization, GeGLU MLPs, rotary
position embeddings, and attention that is global in every third layer and limited to a 128-token window in the
others (Table~\ref{tab:arch}). The shape is a reduced mmBERT-small \citep{marone2025mmbert}: the same hidden size (384) and heads (6), but 12 of
its 22 layers and half its MLP width (576 instead of 1,152), so that the weights can be initialised from it by
selecting layers and MLP channels (\S\ref{sec:training}).

\paragraph{Factorized embedding.}
At hidden size 384, a full 128K-row embedding would hold 49M parameters, more than the rest of the model. We instead
store a 128-dimensional embedding table and project it to the hidden size \citep{lan2020albert}; the masked-LM output
layer projects back to 128 dimensions and reuses the same table. The table holds 16.4M of the encoder's 31.5M
parameters.

\paragraph{Does the large vocabulary pay off?}
Before pretraining we compared shapes of 19--32M parameters, each trained on the same 1.75B characters and
evaluated by whole-word pseudo-log-likelihood in bits per character (WPLL-BPC, \S\ref{sec:results}), which is
comparable across tokenizers (Table~\ref{tab:factor}). The final shape, a 128K factorized vocabulary with 12 layers
(arm D), was 1.1\% better than a 48K vocabulary at full width, the shape of the English Ettin-32M model
\citep{weller2025ettin} (arm A), with no gated test cell more than 3\% worse. The other arms separate the
effects: factorizing the 48K vocabulary alone costs 4.6\% (C); a 96K vocabulary recovers most of that (B0), and
three more layers (B) or the 128K vocabulary (D) recover the rest. The 128K model also needs fewer tokens per character, which made it about 2\% faster per character on
CPU despite its larger output layer.

\begin{table}[t]
\centering
\small
{\setlength{\tabcolsep}{4pt}\adjustbox{max width=\linewidth}{\begin{tabular}{ll}
\toprule
Setting & Value \\
\midrule
Layers & 12 \\
Hidden size & 384 \\
MLP size (GeGLU) & 576 \\
Attention heads & 6 \\
Attention & global every 3 layers, else local window 128 \\
Position encoding & RoPE, theta 160,000 \\
Vocabulary & 128,064 \\
Embedding & factorized, rank 128, shared with output layer \\
Embedding parameters & 16.4M \\
Encoder parameters & 31.5M \\
Pretraining length & 512 tokens \\
\bottomrule
\end{tabular}
}}
\caption{\indim{} architecture.}
\label{tab:arch}
\end{table}

\begin{table}[t]
\centering
\small
{\setlength{\tabcolsep}{4pt}\adjustbox{max width=\linewidth}{\begin{tabular}{llrrr}
\toprule
Arm & Shape & Runs & BPC & vs A \\
\midrule
A & 48K full-width (Ettin-32M shape) & 2 & 1.8988 & +0.0\% \\
B & 96K factorized-128, 15 layers & 2 & 1.8886 & -0.5\% \\
D & 128K factorized-128, 12 layers (InDIM) & 1 & 1.8773 & -1.1\% \\
B0 & 96K factorized-128, 12 layers & 1 & 1.9115 & +0.7\% \\
C & 48K factorized-128 & 1 & 1.9854 & +4.6\% \\
\bottomrule
\end{tabular}
}}
\caption{Factorization check: WPLL-BPC macro-averaged over native, natural romanized and code-mixed test cells
(lower is better), mean over runs. All arms use the same training text and recipe.}
\label{tab:factor}
\end{table}

\section{Data}\label{sec:data}

The pretraining text covers the 12 Indian languages and English in four registers: native script, romanized text,
code-mixed text and English. Native-script text comes from large public web and curated corpora and Wikipedia;
English from an educational web corpus; romanized and code-mixed text from Latin-script web pages, human-typed
romanized sentences and social-media comments. Appendix~\ref{app:data} lists every source with its licence; all are
openly licensed and none is restricted to non-commercial use.

Natural romanized text is scarce: it is a small fraction of the openly licensed text available for these languages.
We therefore supplement it with synthetic romanized and code-mixed text, including the machine-romanized part of
Sangraha \citep{khan2024indicllmsuite}, and keep natural text wherever it exists.

All sources pass through one pipeline: Unicode normalization, language and script identification, document-quality
rules adapted to Indian scripts, masking of personal identifiers, filtering of adult and offensive content with a
classifier, exact and near-duplicate removal within and across sources, and removal of documents that overlap with
our evaluation sets. The training mix samples languages with temperature and caps how often any text is repeated, so
that low-resource languages such as Odia and Assamese are seen often enough without excessive repetition: no text
is repeated more than four times. By tokens, the
mix targets 60\% native script, 17\% romanized, 6\% code-mixed and 15\% English text, plus 2\% documents that
interleave native-script sentences with their romanization. We trained on two versions of the corpus built with the
same rules and mix, the second drawn from a larger pool; each stage samples 10B tokens from its corpus
(\S\ref{sec:training}).

\section{Training}\label{sec:training}

\paragraph{Initialisation from mmBERT-small.}
mmBERT-small \citep{marone2025mmbert} has 22 layers, an MLP width of 1,152 and a 256K vocabulary. We convert it to
the \indim{} shape in four steps. (1) Vocabulary transfer: each of our 128K pieces that also exists in mmBERT's
vocabulary (18\%) copies its embedding; every other piece gets the mean embedding of the mmBERT pieces its text
splits into. (2) Factorization: a truncated SVD of the transferred table gives the 128-dimensional table and the
projection. (3) MLP width: in each layer we keep the 576 GeGLU channels with the largest mean contribution, measured
by running mmBERT on our text. (4) Depth: among 12-layer subsets that keep global attention at every third layer, we
keep the one with the lowest masked-LM loss. The converted model starts with a high masked-LM loss, because its new
vocabulary is only approximately initialised, but recovers within the first 50M training tokens.

\paragraph{Continued training.}
We then train for 21B tokens in three stages (Table~\ref{tab:training}), all with 512-token sequences, 30\% masking,
batches of 256 sequences and a warmup--stable--decay learning-rate schedule. Stage 1 trains for 10B tokens with a
peak learning rate of $8\times10^{-4}$, chosen by a short learning-rate sweep, and a final decay over the last 10\%; its weight decay
($10^{-5}$) was not tuned. Stage 2 continues
from the end of stage 1 on the second corpus for another 10B tokens at a constant learning rate. Stage 3 is a
1B-token decay of the learning rate to zero. Stages 2 and 3 also raise the weight decay to 0.1 and add the activation penalties
described in \S\ref{sec:outliers}. All training ran on a single NVIDIA L40S GPU in bf16 and took about 31 GPU-hours, not counting mmBERT-small's own pretraining.

\begin{table*}[t]
\centering
\small
{\setlength{\tabcolsep}{4pt}\adjustbox{max width=\linewidth}{\begin{tabular}{lllllll}
\toprule
Stage & Tokens & Data & LR & WD & Penalties & Val loss \\
\midrule
1 & 10B & corpus A & 8e-4: 3\% warmup, constant, 1-sqrt decay over last 10\% & 1e-5 & -- & 2.697 \\
2 & +10B & corpus B & 8e-4: 1\% re-warmup, constant & 0.1 & residual & -- (no decay) \\
3 & +1B & corpus B & 8e-4 to 0, 1-sqrt & 0.1 & residual + MLP input & 2.702 \\
\bottomrule
\end{tabular}
}}
\caption{Continued training of \indim{} from the converted mmBERT-small. Validation loss is the masked-LM loss on
the same held-out set after each decay (stage 2 ends at a constant learning rate). All stages: batch of 256
sequences of 512 tokens, 30\% masking, AdamW, bf16.}
\label{tab:training}
\end{table*}

\section{Activation Outliers and Quantisation}\label{sec:outliers}

\begin{figure}[t]
\centering
\includegraphics[width=\columnwidth]{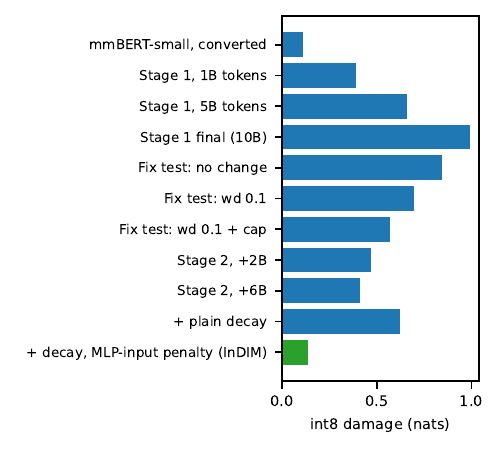}
\caption{int8 damage (increase in masked-LM loss) along the training path.}
\label{fig:int8}
\end{figure}

\paragraph{An inherited outlier that grows.}
After stage 1 the model worked well in fp32 but not in reduced precision. The largest value in the residual stream,
after layer 9, rose from about 3.7K in the converted mmBERT-small to 11K after 1B tokens, 50K after 5B and 68K at
the end of stage 1, beyond the fp16 maximum of 65,504. One channel dominates it from the start, and its largest
values occur on delimiter tokens. In fp16, 1,464 tokens of our test text overflowed, and fine-tuned classifiers built
on this checkpoint returned non-finite logits for 15--22\% of sentiment test rows on average (2--58\% depending
on the seed), the longer ones (Table~\ref{tab:precision-ft}). Dynamic int8
quantisation of every linear layer raised the masked-LM loss by 0.99 nats, against 0.11 for the converted starting
model (Table~\ref{tab:precision}, Figure~\ref{fig:int8}). Outlier dimensions of this kind are known in BERT-style
models \citep{kovaleva2021bertbusters,puccetti2022outliers,bondarenko2021quant}; here the outlier came with the
initial weights, and our continued training amplified it about 18-fold. The same channel is already an outlier in
the unconverted mmBERT-small, after its layers 11 (3.3K) and 18 (4.7K); the conversion drops layer 11. Our recipe,
run on the unconverted model for the steps of our first 1B tokens (half as much text, given its tokenizer), grew
it to 7.4K, against 11K after conversion: the recipe drives the growth and the conversion roughly doubles it.

\paragraph{Fixing fp16: weight decay and a residual cap.}
In a 0.5B-token test from the end of stage 1, raising the AdamW weight decay on weight matrices from $10^{-5}$ to 0.1
roughly halved the outlier, as expected if weight decay controls activation scale \citep{mcclendon2026lifecycle}.
Adding a penalty on residual activations above $10^4$,
\begin{equation}
  \mathcal{L}_{\mathrm{res}} = \sum_{\ell} \Big\langle \sum_{c} \big(\max(0, |h_{\ell,c}| - T)/T\big)^2 \Big\rangle,
\end{equation}
with $T = 10^4$ and weight 0.01, where $h_\ell$ is the residual stream after layer $\ell$ and $\langle\cdot\rangle$ averages over
tokens, held it below about 23K from the start at no loss cost beyond weight decay's 0.026 (constant learning rate,
noise about $\pm$0.015; Table~\ref{tab:ablation}a). We used both in stage 2, after which the largest activation was
6.4K, well below the fp16 limit.

\paragraph{Fixing int8: a penalty on MLP inputs during the decay.}
The int8 damage, however, came back when stage 2's learning rate decayed (0.62 nats after a plain 1B-token decay).
Keeping individual layers in fp32 located it in the inputs of the MLP output projections, the GeGLU activations,
where activation spikes also concentrate in GLU language models \citep{yang2025spikes}, rather than in the residual
stream that the cap controls. We therefore add, only during the final decay (\citet{nrusimha2024actreg} penalise
kurtosis throughout training), a penalty on
MLP-output-projection inputs $z_\ell$ that are large relative to their own root mean square. With
$r_{\ell,c} = |z_{\ell,c}|/\mathrm{rms}(z_\ell)$,
\begin{equation}
  \mathcal{L}_{\mathrm{mlp}} = \sum_{\ell} \Big\langle \sum_{c} \big(\max(0, r_{\ell,c} - R)/R\big)^2 \Big\rangle,
\end{equation}
with $R = 25$, weight 0.1 and the RMS treated as a constant. With this penalty the 1B-token decay ends at the same validation
loss as the plain decay (2.702 against 2.701) and the int8 damage falls to 0.14 nats, close to the converted model's
0.11 (Table~\ref{tab:ablation}b). This decay produced \indim{}. A looser setting ($R = 50$, weight 1) gave 0.17.
Applied from the start to the converted model, the same recipe kept the int8 damage at 0.08 after 1B tokens, against
0.39 without it, at a validation-loss cost of 0.034, part of which is due to the higher weight decay
(Table~\ref{tab:ablation}c). Each setting is a single run.

Inference-time remedies also work \citep{dettmers2022llmint8}: keeping the 13 MLP output projections and the head's
dense layer in fp32 cuts the plain decay's int8 damage from 0.62 to 0.06 nats, but needs per-model exceptions.

\paragraph{Effect on fine-tuned models.}
The fix carries over to fine-tuning (Table~\ref{tab:precision-ft}). Intent classifiers fine-tuned from \indim{}
lose 0.34 accuracy points in int8 against 0.84 for classifiers fine-tuned from the end of stage 1. Sentiment
classifiers built on \indim{} have no non-finite outputs in fp16 and keep the fp32 label for over 99.9\% of test rows,
and for 95--97\% of rows in int8 (88--94\% for stage 1). The pretrained encoder's final hidden
states keep a cosine similarity of 0.999 with fp32 under dynamic int8 in PyTorch, against 0.886 for mmBERT-small,
0.855 for mmBERT-base, 0.661 for IndicBERT v1 and 0.295 for IndicBERT v2 (Table~\ref{tab:cpu}).

\begin{table}[t]
\centering
\small
{\setlength{\tabcolsep}{4pt}\adjustbox{max width=\linewidth}{\begin{tabular}{lrrr}
\toprule
Checkpoint & fp32 & int8 & $\Delta$ \\
\midrule
mmBERT-small converted & 12.345 & 12.455 & +0.11 \\
Stage 1, 1B tokens & 4.296 & 4.689 & +0.39 \\
Stage 1, 5B tokens & 3.973 & 4.635 & +0.66 \\
Stage 1 final (10B, decayed) & 3.728 & 4.720 & +0.99 \\
Fix test: no change (+0.5B) & 3.937 & 4.782 & +0.84 \\
Fix test: wd 0.1 (+0.5B) & 3.957 & 4.653 & +0.70 \\
Fix test: wd 0.1 + residual cap (+0.5B) & 3.961 & 4.530 & +0.57 \\
Stage 2, +2B & 4.069 & 4.538 & +0.47 \\
Stage 2, +6B & 4.300 & 4.714 & +0.41 \\
Stage 2 + plain decay & 3.695 & 4.318 & +0.62 \\
Stage 2 + decay with MLP-input penalty (InDIM-small) & 3.703 & 3.842 & +0.14 \\
\bottomrule
\end{tabular}
}}
\caption{Masked-LM loss in fp32 and with dynamic per-channel int8 quantisation of every linear layer, on held-out
text, from the converted mmBERT-small to \indim{}. Stable checkpoints are taken before any learning-rate decay and
have higher fp32 loss.}
\label{tab:precision}
\end{table}

\begin{table}[t]
\centering
\small
{\setlength{\tabcolsep}{4pt}\adjustbox{max width=\linewidth}{\begin{tabular}{lrrr}
\toprule
Setting & Peak act. & Val. loss & int8 damage \\
\midrule
\multicolumn{4}{l}{\textit{(a) From the end of stage 1, +0.5B tokens at constant learning rate}} \\
Stage-1 recipe (wd $10^{-5}$) & 88K & 2.914 & 0.84 \\
wd 0.1 & 49K & 2.941 & 0.70 \\
wd 0.1 + residual cap & 18K & 2.941 & 0.57 \\
\multicolumn{4}{l}{\textit{(b) Final 1B-token decay from stage 2}} \\
Plain decay & — & 2.701 & 0.62 \\
MLP-input penalty, $R=25$, weight 0.1 (\indim{}) & — & 2.702 & 0.14 \\
MLP-input penalty, $R=50$, weight 1 & — & 2.702 & 0.17 \\
\multicolumn{4}{l}{\textit{(c) From the converted mmBERT-small, first 1B tokens}} \\
Stage-1 recipe & — & 3.329 & 0.39 \\
wd 0.1 + residual cap + MLP-input penalty & — & 3.363 & 0.08 \\
\bottomrule
\end{tabular}
}}
\caption{Outlier fixes, one run each. Peak activation: largest residual value at the end of the run. Validation
losses are comparable only within a group (different held-out sets and points in training). int8 damage: increase
in masked-LM loss under dynamic per-channel int8.}
\label{tab:ablation}
\end{table}

\begin{table*}[t]
\centering
\small
{\setlength{\tabcolsep}{4pt}\adjustbox{max width=\linewidth}{\begin{tabular}{llrrrrrr}
\toprule
Model & Test set & fp32 & fp16 & fp16 NaN & fp16 same & int8 & int8 same \\
\midrule
End of stage 1 & MASSIVE intent (acc.) & 84.82 & 84.82 & 0.0\% (0.0--0.0) & 99.99\% & 83.98 & 94.88\% \\
End of stage 1 & IndicSentiment (macro F1) & 0.591 & 0.500 & 22.4\% (1.5--57.9) & 77.61\% & 0.582 & 88.48\% \\
End of stage 1 & Mixed sentiment set (macro F1) & 0.498 & 0.438 & 15.2\% (1.6--36.6) & 84.82\% & 0.496 & 93.62\% \\
InDIM-small & MASSIVE intent (acc.) & 85.21 & 85.21 & 0.0\% (0.0--0.0) & 99.99\% & 84.87 & 97.00\% \\
InDIM-small & IndicSentiment (macro F1) & 0.618 & 0.618 & 0.0\% (0.0--0.0) & 99.96\% & 0.618 & 94.93\% \\
InDIM-small & Mixed sentiment set (macro F1) & 0.512 & 0.512 & 0.0\% (0.0--0.0) & 99.98\% & 0.512 & 96.48\% \\
\bottomrule
\end{tabular}
}}
\caption{Fine-tuned classifiers in reduced precision, mean of three seeds of plain fine-tuning. fp16 is GPU autocast;
int8 is dynamic per-channel int8 on every linear layer (CPU). NaN: share of rows with non-finite logits (range over
seeds). Same: share of rows whose label matches fp32. Sentiment macro F1 is three-class argmax.}
\label{tab:precision-ft}
\end{table*}

\section{Evaluation and Results}\label{sec:results}

\begin{table*}[t]
\centering
\small
{\setlength{\tabcolsep}{4pt}\adjustbox{max width=\linewidth}{\begin{tabular}{lllrrrrr}
\toprule
Task & Test set & Metric & InDIM-small & IndicBERT v1 & mmBERT-small & IndicBERT v2 & mmBERT-base \\
\midrule
Intent (60 intents) & MASSIVE, 7 langs & acc. & 0.852 & 0.769 & 0.842 & \textbf{0.864} & 0.850 \\
Sentiment & IndicSentiment, 13 langs & acc. & 0.822 & 0.775 & 0.839 & \textbf{0.944} & 0.921 \\
Sentiment & Telugu / English / romanized Hindi & macro F1 & 0.512 & 0.488 & 0.508 & \textbf{0.547} & 0.532 \\
Sentiment (Hinglish) & SentiMix, public human-labelled & weighted F1 & 0.677 & 0.672 & 0.685 & 0.691 & \textbf{0.699} \\
Slot filling (55 types) & MASSIVE, 7 langs & span F1 & 0.700 & 0.454 & 0.680 & \textbf{0.709} & 0.688 \\
PII (27 types) & synthetic test & span F1 & 0.992 & 0.954 & 0.993 & 0.970 & \textbf{0.994} \\
PII & Ylemis India-PII & typed F1 & 0.989 & 0.988 & 0.987 & \textbf{0.990} & 0.989 \\
PII & IndiaPII-Bench & typed F1 & \textbf{0.960} & 0.958 & 0.950 & 0.946 & 0.957 \\
PII & IndicPIIDetX, 14 types & typed F1 & 0.950 & 0.877 & 0.930 & 0.949 & \textbf{0.958} \\
PII & IndicPIIDetX, 27 types & typed F1 & 0.906 & 0.841 & 0.894 & 0.894 & \textbf{0.909} \\
Profanity / abuse (5 labels) & LLM-labelled set, 3,980 texts & macro F1 & 0.703 & 0.665 & 0.725 & 0.722 & \textbf{0.743} \\
Hate & Hindi HateCheck & PR-AUC & 0.749 & 0.725 & 0.742 & 0.744 & \textbf{0.765} \\
Causal reasoning (en train) & IndicCOPA & acc. & 0.533 & 0.526 & 0.530 & \textbf{0.606} & 0.579 \\
Paraphrase (en train) & IndicXParaphrase & acc. & 0.571 & 0.525 & 0.562 & 0.566 & \textbf{0.614} \\
Named entities & Naamapadam, 11 langs & entity F1 & 0.704 & 0.634 & 0.671 & \textbf{0.723} & 0.700 \\
\bottomrule
\end{tabular}
}}
\caption{Fine-tuned results (higher is better). Mean of three seeds; IndicCOPA, IndicXParaphrase and Naamapadam are
single runs. Best per row in bold. IndicBERT v1 does not cover Urdu; the MASSIVE rows include Urdu for every model.}
\label{tab:main}
\end{table*}

\subsection{Protocol}

We compare \indim{} with its parent mmBERT-small (140M), mmBERT-base (307M) and IndicBERT v2 (278M), and with
IndicBERT v1 \citep{kakwani2020indicnlpsuite} as a baseline of the same size (33M; an ALBERT model whose 12 layers
of width 768 share one set of weights). Every model is
fine-tuned with plain supervised training (no distillation) using the same recipe within a task (Appendix~\ref{app:hparams}); only the
learning rate is chosen per model, on the validation set with one seed. The chosen setting is then run with three seeds and we
report the mean. The two English-trained tasks and named-entity recognition were run once per model. We call a difference between two models clear when
it exceeds twice the larger of their two standard deviations over seeds (Appendix~\ref{app:spread}).

\paragraph{Tasks.}
\textbf{Intent and slots}: the seven Indian locales of MASSIVE \citep{fitzgerald2022massive} (Bengali, Hindi,
Kannada, Malayalam, Tamil, Telugu, Urdu), 60 intents and 55 slot types. \textbf{Sentiment}: a three-class classifier
trained on 63K machine-labelled rows in 13 languages and tested only on human-labelled sets: IndicSentiment
\citep{doddapaneni2023indicbertv2}, translated product reviews scored as binary accuracy, and a mixed set of Telugu,
English and romanized Hindi texts with their original labels: Telugu sentences \citep{marreddy2022telugu}, English
and Hindi tweets from XLM-T \citep{barbieri2022xlmt} and Hinglish YouTube comments \citep{shae2977hinglishyt}.
\textbf{Hinglish sentiment}: the public, human-labelled SentiMix set of SemEval-2020 Task 9 \citep{patwa2020sentimix},
romanized Hindi--English tweets in three classes, with its own 14K training, 3K validation and 3K test tweets, scored
by the task's official weighted F1. We checked every test tweet against both pretraining corpora: 5 of 2,996 checkable tweets (0.17\%) share at least half
of their word 8-grams with them, and all 20 control passages we planted were found.
\textbf{PII detection}: 27 entity types, tested on the held-out split of our own synthetic data and on three
independent benchmarks, Ylemis India-PII \citep{ylemis2026}, IndiaPII-Bench \citep{sodani2026indiapii} and
IndicPIIDetX \citep{indicpiidetx2026}, the last scored both on the 14 types every compared model can name and on all
27. \textbf{Abuse}: five labels (profanity, insult, hate, sexual, offensive) scored on a held-out set of 3,980 texts
labelled by two LLMs with a third resolving disagreements (not human-checked), and hate detection on the Hindi part of Multilingual
HateCheck \citep{rottger2022mhc}. \textbf{Cross-lingual transfer}: COPA \citep{roemmele2011copa,wang2019superglue}
and PAWS \citep{zhang2019paws} training data in English, tested on IndicCOPA and IndicXParaphrase
\citep{doddapaneni2023indicbertv2}. \textbf{Named entities}: Naamapadam \citep{mhaske2023naamapadam}, trained on
10K sentences per language and tested on 11 languages.

\paragraph{Without fine-tuning.}
We score masked-word prediction by whole-word pseudo-log-likelihood in bits per character (WPLL-BPC), which is
comparable across tokenizers. Each word is masked together with 30\% of the surrounding 1,200 characters of
context, matching the masking density of pretraining; this keeps the spread between training seeds under 0.3\%
(up to 15\% when scoring words in isolation). The text is held out
from our pretraining corpus but drawn from the same kinds of sources, so this measure favours \indim{}. We also
measure cross-lingual retrieval on FLORES devtest \citep{nllb2022} with mean-pooled embeddings, raw and with each
language's mean embedding subtracted (centered), and CPU latency on an 8-core desktop processor.

\subsection{Results}

\paragraph{Fine-tuned tasks.}
Table~\ref{tab:main} gives all results and Appendix~\ref{app:spread} the standard deviations. Against its parent
(Figure~\ref{fig:parent} in Appendix~\ref{app:extra}), \indim{} is clearly better on intent (+1.0 points), slot filling (+2.0) and IndicPIIDetX
with 14 types (+2.0), and level on the other nine benchmarks with three seeds; it is not clearly worse on any. Its
mean is lower on abuse detection ($-$2.2) and IndicSentiment ($-$1.7), but both differences are within seed variation
(standard deviations 0.017 and 0.019). Of the single-run benchmarks, named entities show the largest difference
(+3.3).

The two large models are the strongest: IndicBERT v2 (278M) on intent, slot filling, our sentiment sets and named
entities, and mmBERT-base (307M) on SentiMix, PII, abuse and hate detection. \indim{} is clearly ahead of it on our synthetic PII test and
on IndicPIIDetX with 27 types, level on the other three PII benchmarks and on abuse and hate detection, about one
point behind on intent and slot filling and two on named entities, and clearly behind on sentiment, most of all on
IndicSentiment (0.822 against 0.944) and by 1.4 points on the Hinglish SentiMix set. On IndicSentiment \indim{}'s shortfall against mmBERT-small comes mainly from
English, Hindi and Urdu (Appendix~\ref{app:perlang}). Two untested factors may contribute: machine-generated training labels, and
IndicSentiment's translated product reviews, unlike most of the training data.
On SentiMix, whose training data is human-labelled Hinglish, all five models are within 2.7 points (0.672--0.699);
the task's mBERT baseline scored 0.654.
Against mmBERT-base, \indim{} is level on intent and clearly ahead on slot filling (+1.2), but clearly behind on
IndicSentiment, SentiMix and abuse detection ($-$4.0), and by under one point on our synthetic PII test and
IndicPIIDetX with 14 types.

IndicBERT v1, the only other model of \indim{}'s size, is clearly behind it on seven of the 12 benchmarks with three
seeds: intent (0.769 against 0.852), both sentiment test sets of our classifier, slot filling (0.454 against 0.700),
our synthetic PII test and IndicPIIDetX (0.841 against 0.906 with 27 types). It is level with it on SentiMix, Ylemis,
IndiaPII-Bench, abuse (0.665 against 0.703) and hate detection, and 7 points behind on named entities (single runs).
On our PII test it is furthest behind on the 353 texts longer than 512 tokens (0.854 against 0.996). Excluding Urdu,
which it does not cover, raises its intent accuracy only to 0.778 and leaves its abuse score almost unchanged (0.666). On intent it was unstable at learning rates of $2\times10^{-4}$ and above (Appendix~\ref{app:hparams}).

\paragraph{Without fine-tuning.}
\indim{} has the lowest WPLL-BPC on every Indian-language register, with the largest margins on romanized text
(Table~\ref{tab:bpc}, Appendix~\ref{app:extra}), and is worse than the mmBERT models on English. In cross-lingual retrieval
(Table~\ref{tab:retrieval}) IndicBERT v2 is far ahead on native script (0.946 accuracy@1 against 0.502), while
\indim{} is best on English-to-romanized retrieval (0.345 against at most 0.141). No model was trained for sentence similarity, and only IndicBERT v2's raw embeddings are well aligned across languages.

\paragraph{Speed.}
At 512 tokens, \indim{} is 2.7$\times$ faster than mmBERT-small and 4.1$\times$ (8 threads) to 4.5$\times$ (one thread)
faster than IndicBERT v2 (Table~\ref{tab:cpu}). IndicBERT v1 is as small as \indim{} but as slow as IndicBERT v2 (157 against 153 ms), since its shared layers still run 12 times.

\section*{Limitations}\label{sec:limitations}

\paragraph{One small model.} We train and evaluate a single 32M-parameter model. It is clearly behind 278--307M
encoders on sentiment and native-script retrieval, and behind mmBERT-base on abuse detection, and we have not tested whether
the same recipe closes these gaps at larger sizes.

\paragraph{Continued training.} \indim{} starts from mmBERT-small. We do not compare against a model trained from
scratch on the same data, so we cannot separate how much of the result comes from the inherited weights. The
training compute we report excludes the compute behind mmBERT-small.

\paragraph{English and transfer.} English is \indim{}'s weakest language, and transfer from English-only training
data to Indian languages is weak for all models we tested: on IndicCOPA and IndicXParaphrase they score 0.52--0.61
against a chance level of 0.50, from single runs.

\paragraph{Evaluation coverage.} Romanized and code-mixed text is the motivation for this work, but few public
benchmarks contain it; our fine-tuned evaluation of romanized text rests mainly on two sentiment sets (the public
Hinglish SentiMix set and our mixed set), the romanized rows of our PII test set and masked-word scores on text from
the same kinds of sources as our pretraining data.
Several test sets are machine-labelled or synthetic: the abuse test set is labelled by LLMs, our PII test set is
synthetic, and the Ylemis benchmark is released by a vendor without a paper. Only some of the 11 Naamapadam test
languages are labelled by hand, and its Assamese test set has 51 sentences.

\paragraph{Biases and use.} \indim{} is trained on web text and can reproduce its biases; offensive-content
filtering reduces but does not remove harmful text. It is a base model for fine-tuning classifiers and taggers. It
should not be used for decisions about individual people, such as hiring, credit, moderation penalties or
surveillance, without evaluation on the target data and human review of each case.

\section*{Use of AI Assistants}

We used an AI assistant (Claude) for code, experiment scripts and drafting. The authors designed the study, checked
all results against the raw outputs and take full responsibility for the content.

\bibliography{references}

\appendix
\section{Pretraining Data Sources}\label{app:data}

Table~\ref{tab:data} lists every source of the pretraining text with its register and licence. Both versions of the
corpus use all of these sources. The IndicXlit transliteration model \citep{madhani2022aksharantar} is a tool, not a
text source: we use it to build romanized lexicons.

\begin{table*}[h]
\centering
\small
{\setlength{\tabcolsep}{4pt}\adjustbox{max width=\linewidth}{\begin{tabular}{lll}
\toprule
Source & Register & Licence \\
\midrule
IndicCorp v2 \citep{doddapaneni2023indicbertv2} & native & CC0 1.0 \\
Sangraha, verified \citep{khan2024indicllmsuite} & native & CC BY 4.0 \\
Sangraha, unverified \citep{khan2024indicllmsuite} & native & CC BY 4.0 \\
FineWeb-2, native script \citep{penedo2025fineweb2} & native & ODC-By 1.0 \\
HPLT v2, cleaned \citep{burchell2025hplt} & native & CC0 1.0 (packaging); web content \\
FineWeb-2, Latin script \citep{penedo2025fineweb2} & romanized & ODC-By 1.0 \\
DravidianCodeMix \citep{chakravarthi2022dravidiancodemix} & mixed (comments) & CC BY 4.0 \\
Roman Urdu (UCI) \citep{sharf2017romanurdu} & romanized & CC BY 4.0 \\
FineWeb-Edu, 10BT sample \citep{penedo2024fineweb} & English & ODC-By 1.0 \\
Sangraha, synthetic romanized \citep{khan2024indicllmsuite} & romanized (synthetic) & CC BY 4.0 (from English Wikipedia, CC BY-SA 4.0) \\
Dakshina, romanized dev \citep{roark2020dakshina} & romanized (human) & CC BY-SA 4.0 \\
Wikipedia \citep{wikipedia} & native & CC BY-SA 4.0 and GFDL \\
IndicXlit \citep{madhani2022aksharantar} (transliteration model) & romanized (tool) & MIT \\
\bottomrule
\end{tabular}
}}
\caption{Pretraining sources. Licences as stated by each source; HPLT is released under CC0 as packaging, with the
underlying web content keeping its own terms.}
\label{tab:data}
\end{table*}

\section{Hyperparameters}\label{app:hparams}

\paragraph{Pretraining.} Table~\ref{tab:training} (\S\ref{sec:training}) gives the settings of the three stages.

\paragraph{Fine-tuning.} All runs use AdamW with weight decay 0.01 and 6\% warmup, and select the checkpoint on the
validation set. Within a task every model uses the same recipe, except where noted below; only the learning rate
differs (Table~\ref{tab:hparams}).
\begin{itemize}
\item \textbf{Intent}: up to 10 epochs, sequences of at most 96 tokens, batches of up to 2,048 tokens, two
  evaluations per epoch, early stopping after four evaluations without improvement in accuracy.
\item \textbf{Sentiment}: up to 4 epochs, 256 tokens, batches of up to 16,384 tokens, early stopping on macro F1 with
  patience 3.
\item \textbf{Abuse}: up to 3 epochs, 256 tokens, batches of up to 16,384 tokens, patience 3.
\item \textbf{PII and slot filling}: token classification with BIO tags, 6 epochs, batches of up to 16,384 tokens,
  selection on validation span F1.
\item \textbf{IndicCOPA}: batch 16, 10 epochs, 128 tokens. \textbf{IndicXParaphrase} and \textbf{Naamapadam}: batch 32,
  3 epochs, 128 tokens. One run per learning rate; we report the run with the best validation score.
\item \textbf{SentiMix}: batch 32, 4 epochs, 128 tokens, two evaluations per epoch, selection on validation weighted
  F1; three learning rates with seed 42, then seeds 1 and 2 at the chosen rate.
\item \textbf{IndicBERT v1}: the tokenizer is loaded with accents kept, since its default setting strips Indic vowel
  signs. When the chosen learning rate was the largest one tried, we extended the grid upward (doubling, up to
  $4\times10^{-4}$). On intent this exposed an instability: with fp16 mixed precision, one of three seeds at
  $2\times10^{-4}$ and two of three at $4\times10^{-4}$ predicted a single class from the first evaluation and never
  recovered, although seed 42 scored slightly higher on validation at these rates (0.789 and 0.794 against 0.770).
  We therefore report $10^{-4}$, where all three seeds trained normally. Rerun in fp32, the stuck seed at
  $2\times10^{-4}$ did learn but reached only 0.698 validation accuracy.
\end{itemize}

\begin{table*}[h]
\centering
\small
{\setlength{\tabcolsep}{4pt}\adjustbox{max width=\linewidth}{\begin{tabular}{llllll}
\toprule
Task & InDIM-small & IndicBERT v1 & mmBERT-small & IndicBERT v2 & mmBERT-base \\
\midrule
Intent (MASSIVE) & 1e-4, 2e-4, \textbf{4e-4}, 8e-4 & 2e-5, 5e-5, \textbf{1e-4}, 2e-4, 4e-4 & 1e-4, \textbf{2e-4} & 2e-5, 3e-5, \textbf{5e-5} & 3e-5, \textbf{5e-5} \\
Sentiment & 2e-4, \textbf{4e-4}, 8e-4 & 2e-5, \textbf{5e-5}, 1e-4 & 5e-5, \textbf{1e-4}, 2e-4 & 2e-5, \textbf{3e-5}, 5e-5 & \textbf{2e-5}, 3e-5, 5e-5 \\
Slot filling (MASSIVE) & 2e-4, 4e-4, \textbf{8e-4} & 2e-5, 5e-5, \textbf{1e-4}, 2e-4 & 1e-4, \textbf{2e-4} & 3e-5, \textbf{5e-5} & 5e-5, \textbf{8e-5} \\
PII & \textbf{2e-4}, 4e-4, 8e-4 & 2e-5, 5e-5, 1e-4, \textbf{2e-4} & \textbf{2e-4}, 5e-4 & 3e-5, \textbf{5e-5} & \textbf{3e-5}, 5e-5, 8e-5 \\
Abuse & 2e-4, \textbf{4e-4}, 8e-4 & 2e-5, 5e-5, \textbf{1e-4}, 2e-4 & 5e-5, \textbf{1e-4} & 3e-5, \textbf{5e-5} & 3e-5, 5e-5, \textbf{8e-5} \\
IndicCOPA (en train) & \textbf{2e-4}, 4e-4 & 2e-5, \textbf{5e-5}, 1e-4 & \textbf{5e-5}, 1e-4 & 3e-5, \textbf{5e-5} & \textbf{3e-5}, 5e-5 \\
IndicXParaphrase (en train) & \textbf{2e-4}, 4e-4 & 2e-5, 5e-5, \textbf{1e-4}, 2e-4 & \textbf{5e-5}, 1e-4 & \textbf{3e-5}, 5e-5 & 3e-5, \textbf{5e-5} \\
Naamapadam & \textbf{2e-4}, 4e-4 & 2e-5, 5e-5, 1e-4, \textbf{2e-4}, 4e-4 & \textbf{5e-5}, 1e-4 & \textbf{3e-5}, 5e-5 & \textbf{3e-5}, 5e-5 \\
SentiMix Hinglish & 1e-4, \textbf{2e-4}, 4e-4 & 2e-5, \textbf{5e-5}, 1e-4 & \textbf{3e-5}, 5e-5, 1e-4 & 2e-5, \textbf{3e-5}, 5e-5 & \textbf{2e-5}, 3e-5, 5e-5 \\
\bottomrule
\end{tabular}
}}
\caption{Learning rates tried for each task and model (seed 42); the one in bold was chosen on validation and used
for all reported runs, except IndicBERT v1 on intent (see text).}
\label{tab:hparams}
\end{table*}

\section{Seed Variation}\label{app:spread}

Table~\ref{tab:spread} gives the mean and standard deviation over three fine-tuning seeds for every benchmark in
Table~\ref{tab:main}, and how \indim{} compares with mmBERT-small, IndicBERT v2 and IndicBERT v1 under our rule: a difference is
clear when it exceeds twice the larger of the two standard deviations. With three seeds this rule is a rough guide,
not a significance test.

\begin{table*}[t]
\centering
\small
{\setlength{\tabcolsep}{4pt}\adjustbox{max width=\linewidth}{\begin{tabular}{lrrrrrlll}
\toprule
Test set & InDIM-small & IndicBERT v1 & mmBERT-small & IndicBERT v2 & mmBERT-base & vs mmBERT-s. & vs IndicBERT v2 & vs IndicBERT v1 \\
\midrule
Intent: MASSIVE, 7 langs & 0.852 $\pm$ 0.001 & 0.769 $\pm$ 0.004 & 0.842 $\pm$ 0.000 & 0.864 $\pm$ 0.001 & 0.850 $\pm$ 0.003 & better & worse & better \\
Sentiment: IndicSentiment, 13 langs & 0.822 $\pm$ 0.019 & 0.775 $\pm$ 0.014 & 0.839 $\pm$ 0.005 & 0.944 $\pm$ 0.003 & 0.921 $\pm$ 0.004 & level & worse & better \\
Sentiment: Telugu / English / romanized Hindi & 0.512 $\pm$ 0.006 & 0.488 $\pm$ 0.010 & 0.508 $\pm$ 0.019 & 0.547 $\pm$ 0.002 & 0.532 $\pm$ 0.012 & level & worse & better \\
Sentiment: SentiMix, public human-labelled & 0.677 $\pm$ 0.006 & 0.672 $\pm$ 0.004 & 0.685 $\pm$ 0.003 & 0.691 $\pm$ 0.005 & 0.699 $\pm$ 0.010 & level & worse & level \\
Slot filling: MASSIVE, 7 langs & 0.700 $\pm$ 0.003 & 0.454 $\pm$ 0.008 & 0.680 $\pm$ 0.002 & 0.709 $\pm$ 0.002 & 0.688 $\pm$ 0.002 & better & worse & better \\
PII: synthetic test & 0.992 $\pm$ 0.000 & 0.954 $\pm$ 0.004 & 0.993 $\pm$ 0.000 & 0.970 $\pm$ 0.009 & 0.994 $\pm$ 0.000 & level & better & better \\
PII: Ylemis India-PII & 0.989 $\pm$ 0.003 & 0.988 $\pm$ 0.002 & 0.987 $\pm$ 0.003 & 0.990 $\pm$ 0.003 & 0.989 $\pm$ 0.003 & level & level & level \\
PII: IndiaPII-Bench & 0.960 $\pm$ 0.005 & 0.958 $\pm$ 0.006 & 0.950 $\pm$ 0.008 & 0.946 $\pm$ 0.007 & 0.957 $\pm$ 0.001 & level & level & level \\
PII: IndicPIIDetX, 14 types & 0.950 $\pm$ 0.001 & 0.877 $\pm$ 0.002 & 0.930 $\pm$ 0.004 & 0.949 $\pm$ 0.002 & 0.958 $\pm$ 0.003 & better & level & better \\
PII: IndicPIIDetX, 27 types & 0.906 $\pm$ 0.003 & 0.841 $\pm$ 0.002 & 0.894 $\pm$ 0.007 & 0.894 $\pm$ 0.005 & 0.909 $\pm$ 0.004 & level & better & better \\
Profanity / abuse: LLM-labelled set, 3,980 texts & 0.703 $\pm$ 0.017 & 0.665 $\pm$ 0.026 & 0.725 $\pm$ 0.016 & 0.722 $\pm$ 0.006 & 0.743 $\pm$ 0.012 & level & level & level \\
Hate: Hindi HateCheck & 0.749 $\pm$ 0.009 & 0.725 $\pm$ 0.020 & 0.742 $\pm$ 0.007 & 0.744 $\pm$ 0.004 & 0.765 $\pm$ 0.012 & level & level & level \\
Causal reasoning: IndicCOPA & 0.533 (1 run) & 0.526 (1 run) & 0.530 (1 run) & 0.606 (1 run) & 0.579 (1 run) & single run & single run & single run \\
Paraphrase: IndicXParaphrase & 0.571 (1 run) & 0.525 (1 run) & 0.562 (1 run) & 0.566 (1 run) & 0.614 (1 run) & single run & single run & single run \\
Named entities: Naamapadam, 11 langs & 0.704 (1 run) & 0.634 (1 run) & 0.671 (1 run) & 0.723 (1 run) & 0.700 (1 run) & single run & single run & single run \\
\bottomrule
\end{tabular}
}}
\caption{Fine-tuned results, mean $\pm$ standard deviation over three seeds. The last three columns compare
\indim{} with each model: better, level or worse; single-run rows are not compared.}
\label{tab:spread}
\end{table*}

\section{Per-language Results}\label{app:perlang}

Tables~\ref{tab:perlang-intent}--\ref{tab:perlang-ner} break down three of the main results by language. On
IndicSentiment, \indim{}'s gap to mmBERT-small is largest on English, Urdu and Hindi. On Naamapadam every model
scores about 0.25 F1 on Odia, and the Assamese test set has only 51 sentences.

\begin{table}[h]
\centering
\small
{\setlength{\tabcolsep}{4pt}\adjustbox{max width=\linewidth}{\begin{tabular}{lrrrr}
\toprule
Lang. & InDIM-small & mmBERT-small & IndicBERT v2 & mmBERT-base \\
\midrule
bn & 85.9 & 84.3 & \textbf{87.0} & 84.7 \\
hi & 86.1 & 85.3 & \textbf{87.7} & 86.9 \\
kn & 85.1 & 83.7 & \textbf{85.9} & 84.1 \\
ml & 85.2 & 84.5 & \textbf{86.7} & 85.2 \\
ta & 84.3 & 83.2 & \textbf{85.4} & 84.2 \\
te & 84.5 & 83.8 & \textbf{86.3} & 84.7 \\
ur & 85.4 & 84.4 & \textbf{85.9} & 85.6 \\
\bottomrule
\end{tabular}
}}
\caption{MASSIVE intent accuracy by locale, mean of three seeds.}
\label{tab:perlang-intent}
\end{table}

\begin{table}[h]
\centering
\small
{\setlength{\tabcolsep}{4pt}\adjustbox{max width=\linewidth}{\begin{tabular}{lrrrr}
\toprule
Lang. & InDIM-small & mmBERT-small & IndicBERT v2 & mmBERT-base \\
\midrule
as & 0.829 & 0.837 & \textbf{0.946} & 0.894 \\
bn & 0.822 & 0.829 & \textbf{0.951} & 0.927 \\
en & 0.852 & 0.942 & 0.949 & \textbf{0.968} \\
gu & 0.839 & 0.837 & \textbf{0.946} & 0.928 \\
hi & 0.839 & 0.881 & 0.945 & \textbf{0.949} \\
kn & 0.791 & 0.786 & \textbf{0.928} & 0.896 \\
ml & 0.816 & 0.822 & \textbf{0.939} & 0.916 \\
mr & 0.846 & 0.873 & \textbf{0.952} & 0.940 \\
or & 0.795 & 0.771 & \textbf{0.941} & 0.850 \\
pa & 0.864 & 0.838 & \textbf{0.944} & 0.926 \\
ta & 0.824 & 0.848 & \textbf{0.946} & 0.932 \\
te & 0.781 & 0.783 & \textbf{0.947} & 0.906 \\
ur & 0.793 & 0.861 & 0.935 & \textbf{0.938} \\
\bottomrule
\end{tabular}
}}
\caption{IndicSentiment binary accuracy by language, mean of three seeds.}
\label{tab:perlang-isent}
\end{table}

\begin{table}[h]
\centering
\small
{\setlength{\tabcolsep}{4pt}\adjustbox{max width=\linewidth}{\begin{tabular}{lrrrr}
\toprule
Lang. & InDIM-small & mmBERT-small & IndicBERT v2 & mmBERT-base \\
\midrule
as & \textbf{0.560} & 0.490 & 0.489 & 0.553 \\
bn & 0.759 & 0.733 & \textbf{0.806} & 0.764 \\
gu & 0.796 & 0.767 & \textbf{0.815} & 0.775 \\
hi & 0.802 & 0.775 & \textbf{0.814} & 0.808 \\
kn & 0.798 & 0.745 & \textbf{0.811} & 0.770 \\
ml & 0.792 & 0.763 & \textbf{0.836} & 0.780 \\
mr & 0.799 & 0.796 & \textbf{0.830} & 0.811 \\
or & 0.246 & 0.226 & 0.239 & \textbf{0.253} \\
pa & 0.697 & 0.657 & \textbf{0.719} & 0.679 \\
ta & 0.691 & 0.655 & \textbf{0.754} & 0.709 \\
te & 0.803 & 0.775 & \textbf{0.842} & 0.802 \\
\bottomrule
\end{tabular}
}}
\caption{Naamapadam entity F1 by language, one run per model.}
\label{tab:perlang-ner}
\end{table}

\section{Additional Results}\label{app:extra}

\begin{figure}[t]
\centering
\includegraphics[width=\columnwidth]{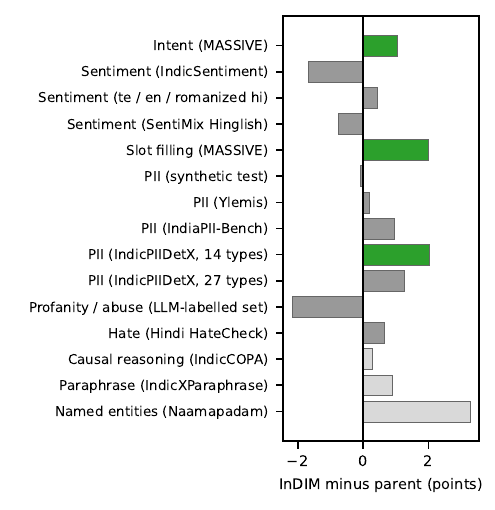}
\caption{\indim{} minus its parent mmBERT-small on each benchmark, in points (accuracy and F1 scaled to 0--100).
Green: clearly better (difference above twice the larger seed standard deviation); dark grey: level; light grey:
single runs, not compared. IndicCOPA and IndicXParaphrase are near chance level. Table~\ref{tab:main} compares all five models.}
\label{fig:parent}
\end{figure}

\begin{table*}[t]
\centering
\small
{\setlength{\tabcolsep}{4pt}\adjustbox{max width=\linewidth}{\begin{tabular}{lrrrr}
\toprule
Text & InDIM-small & mmBERT-small & IndicBERT v2 & mmBERT-base \\
\midrule
All Indic (macro) & \textbf{1.571} & 2.314 & 2.895 & 2.153 \\
Native script & \textbf{1.263} & 1.737 & 1.744 & 1.536 \\
Romanized (natural) & \textbf{1.856} & 3.051 & 4.304 & 2.946 \\
Romanized (transliterated) & \textbf{1.410} & 2.907 & 4.479 & 2.767 \\
Code-mixed & \textbf{2.146} & 2.377 & 3.339 & 2.197 \\
English & 0.986 & 0.731 & 1.029 & \textbf{0.597} \\
\bottomrule
\end{tabular}
}}
\caption{WPLL-BPC by register, macro-averaged over languages (lower is better). Held-out text from the same kinds of
sources as \indim{}'s pretraining data.}
\label{tab:bpc}
\end{table*}

\begin{table*}[t]
\centering
\small
{\setlength{\tabcolsep}{4pt}\adjustbox{max width=\linewidth}{\begin{tabular}{lrrrr}
\toprule
Direction & InDIM-small & mmBERT-small & IndicBERT v2 & mmBERT-base \\
\midrule
English → native, centered & 0.502 & 0.248 & \textbf{0.946} & 0.721 \\
Native → English, centered & 0.513 & 0.228 & \textbf{0.958} & 0.748 \\
English → romanized (translit.), centered & \textbf{0.345} & 0.077 & 0.099 & 0.141 \\
English → native, raw & 0.133 & 0.070 & \textbf{0.885} & 0.201 \\
\bottomrule
\end{tabular}
}}
\caption{Cross-lingual retrieval on FLORES devtest, accuracy@1 macro-averaged over languages.}
\label{tab:retrieval}
\end{table*}

\begin{table*}[t]
\centering
\small
{\setlength{\tabcolsep}{4pt}\adjustbox{max width=\linewidth}{\begin{tabular}{lrrrr}
\toprule
Model & Params & 8 threads & 1 thread & int8 cos. \\
\midrule
InDIM-small & 31.5M & 8 / 12 / 37 & 22 / 40 / 183 & 0.999 \\
IndicBERT v1 & 33.4M & 27 / 43 / 157 & 112 / 217 / 822 & 0.661 \\
mmBERT-small & 140.5M & 20 / 30 / 99 & 63 / 117 / 494 & 0.886 \\
IndicBERT v2 & 278.0M & 28 / 44 / 153 & 113 / 212 / 819 & 0.295 \\
mmBERT-base & 306.9M & 40 / 62 / 212 & 155 / 268 / 1158 & 0.855 \\
\bottomrule
\end{tabular}
}}
\caption{CPU latency of the encoder (median, batch 1, PyTorch fp32, Intel i7-10700) and cosine similarity of the
last hidden state between dynamic int8 and fp32.}
\label{tab:cpu}
\end{table*}

\section{Release Contents}\label{app:release}

We release the following on Hugging Face under Apache-2.0 (\indim{} was initialised from mmBERT-small, which is
MIT-licensed):
\begin{itemize}
\item \textbf{InDIM-small} \citep{indim2026}: the pretrained encoder with its tokenizer and model code. It can be used
  for masked-word prediction or fine-tuned with the standard ModernBERT sequence- and token-classification heads. ONNX
  exports of the encoder are included in fp32 and dynamic int8.
\item Four task models fine-tuned from it, each with PyTorch weights, an fp32 ONNX export and example scripts:
  an intent classifier (MASSIVE, 7 languages), a three-class sentiment classifier, a PII extractor (27 entity types)
  and an abuse detector (five labels). The task models come with fp32 ONNX files only, because dynamic int8 changed
  3--7\% of their decisions in our tests.
\end{itemize}

\end{document}